\documentclass[letterpaper,10pt,conference]{ieeeconf}
\IEEEoverridecommandlockouts
\usepackage[letterpaper,margin=1in]{geometry}
\usepackage[T1]{fontenc}
\usepackage[protrusion=false]{microtype}
\usepackage{graphicx}
\usepackage{capt-of}
\usepackage{needspace}
\usepackage{amsmath,amssymb}
\usepackage{booktabs}
\usepackage{cite}
\usepackage{latexml}
\let\originalthebibliography\thebibliography
\renewcommand{\thebibliography}[1]{\originalthebibliography{#1}\interlinepenalty=10000\clubpenalty=10000\widowpenalty=10000}
\usepackage{xcolor}
\usepackage[hidelinks]{hyperref}
\hypersetup{pdftitle={ARISE: Augmented-Reality Intervention with Action Preview and Spatial Editing for Robot Policy Adaptation},pdfauthor={Yuan Fang, Han Xue, Cewu Lu, Chuan Wen},pdfsubject={Public preprint}}
\newcommand{\sys}{ARISE}
\newtheorem{proposition}{Proposition}

\title{\LARGE\bf ARISE: Augmented-Reality Intervention with Action Preview and Spatial Editing for Robot Policy Adaptation}
\iflatexml
\usepackage{authblk}
\author[1,2]{Yuan Fang}
\author[1]{Han Xue}
\author[1,2,3]{Cewu Lu}
\author[1]{Chuan Wen}
\affil[1]{Shanghai Jiao Tong University}
\affil[2]{Shanghai Innovation Institute}
\affil[3]{Noematrix Ltd.}
\else
\author{Yuan Fang$^{1,2}$, Han Xue$^{1}$, Cewu Lu$^{1,2,3}$, Chuan Wen$^{1,\dagger}$\\
\small \href{https://seeple.github.io/arise/}{\textbf{seeple.github.io/arise/}}\\
\small $^{1}$Shanghai Jiao Tong University\quad $^{2}$Shanghai Innovation Institute\quad $^{3}$Noematrix Ltd.\quad $^{\dagger}$Corresponding author.
}
\fi
\iflatexml\else
\IEEEaftertitletext{\vspace{-12pt}}
\fi
\begin{document}
\maketitle
\thispagestyle{empty}
\pagestyle{empty}
\raggedbottom
\setlength{\textfloatsep}{2pt plus 2pt minus 1pt}
\setlength{\dbltextfloatsep}{2pt plus 2pt minus 1pt}
\setlength{\dblfloatsep}{4pt plus 2pt minus 1pt}
\setlength{\floatsep}{2pt plus 2pt minus 1pt}
\setlength{\abovecaptionskip}{2pt}
\AddToHook{cmd/section/before}{\vspace{-5pt}}
\AddToHook{cmd/subsection/before}{\vspace{-4pt}}
\AddToHook{env/equation/begin}{%
  \addtolength{\abovedisplayskip}{-4pt}%
  \addtolength{\belowdisplayskip}{-4pt}%
  \addtolength{\belowdisplayshortskip}{-3pt}}

\begin{abstract}
Imitation learning policies usually suffer from covariate shift at deployment---the policy-induced state distribution might drift from the expert training distribution, causing unexpected failures. Human corrections at learner-visited states can help adapt the policy. Traditional takeover-based human intervention, however, often reveals errors only after they unfold and can force operators to replace the policy's predicted actions. We present \sys{}, a policy-aware augmented-reality human-in-the-loop correction system that, after each policy inference, renders the active action chunk as a spatially registered end-effector trajectory. Before execution resumes, an operator can locally edit future waypoints to correct anticipated errors while retaining useful proposed motion. These edits yield executed corrections for data-efficient policy fine-tuning (FT for short) and aligned original--corrected action pairs that support a compact residual predictor over a frozen base policy, enabling parameter-efficient adaptation. Across three real-robot tasks, including long-horizon and precise manipulation tasks, \sys{} improves mean task success from 10.6\% for the base policies to 91.9\% with finetuning and 85.3\% with residual adaptation within two policy-update rounds. \sys{} makes policy predictions observable and editable, providing a direct interface for corrective robot policy adaptation.
\end{abstract}
\iflatexml
\begin{center}
Corresponding author: Chuan Wen.\\
Project page: \href{https://seeple.github.io/arise/}{\textbf{seeple.github.io/arise/}}
\end{center}
\fi

\section{Introduction}
Imitation learning enables robots to acquire manipulation skills from expert demonstrations. Yet, at deployment, a learned policy can encounter covariate shift: the state distribution induced by the policy can gradually deviate from the expert's training distribution, leading to unexpected loss of control and task failures. One effective way to address this mismatch is to use human intervention to correct policy errors at learner-visited states and iteratively improve the policy with the resulting supervision, as in Dataset Aggregation (DAgger)~\cite{ross2011dagger}. In robotics, human-gated intervention makes this process practical by concentrating supervision on states where the deployed policy requires correction~\cite{kelly2019hg,mandlekar2020iwr}. Prior work motivates collecting corrections at critical task bottlenecks and retaining the policy's useful behavior through delta corrections~\cite{mandlekar2020iwr,xu2025crdagger}. We focus on two requirements: intervening before harmful actions execute, and correcting anticipated errors with minimal changes to useful proposed motion.

\begin{figure}[!t]
\centering
\includegraphics[width=\columnwidth]{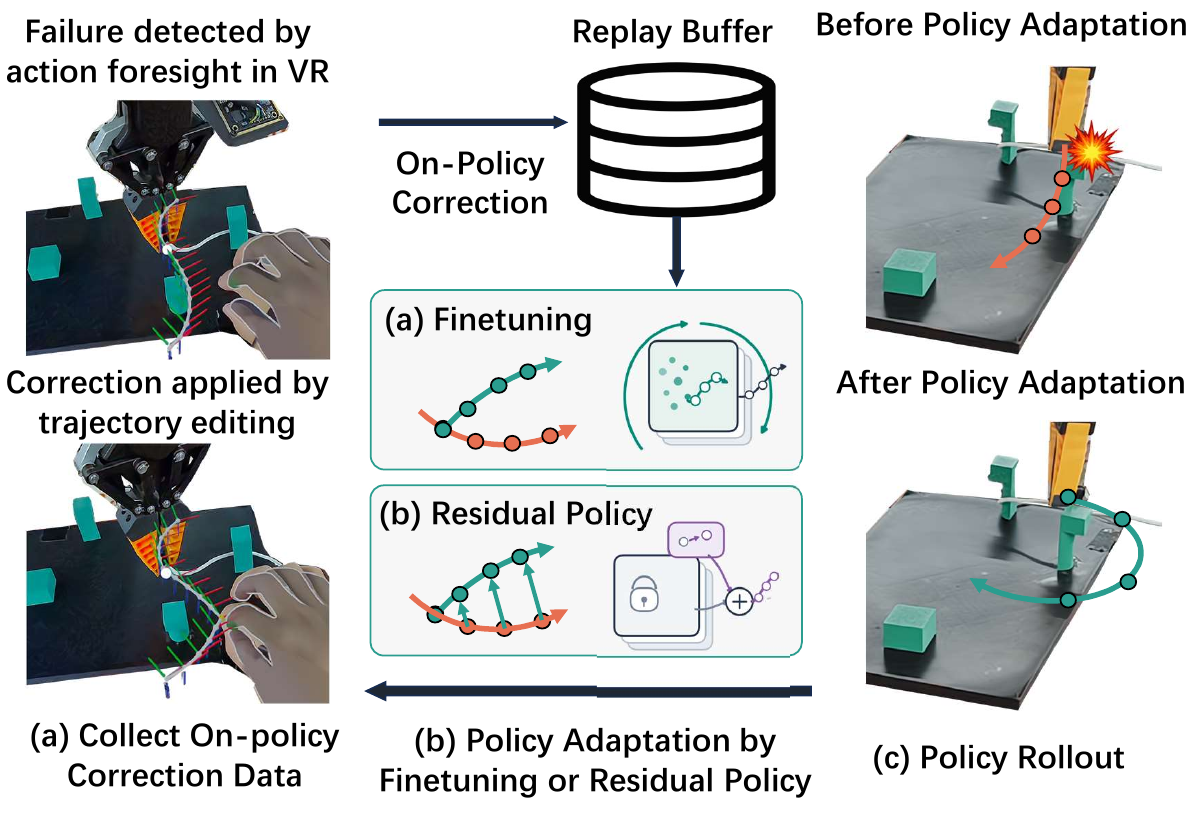}
\caption{Overview of \sys{}. (a) \sys{} previews the active action chunk, holds execution during spatial editing, and executes the corrected suffix to collect proposal-relative corrections. (b) The collected data supports either FT of a Diffusion Policy from executed corrections or residual adaptation from aligned original--corrected action pairs. (c) A policy adapted with \sys{} corrects failure patterns encountered by the pre-adaptation policy.}
\label{fig:teaser}
\end{figure}

Collecting useful corrections is difficult when operators cannot see the policy's upcoming motion: they must decide both \emph{when} to intervene and \emph{how} to correct the policy. Without a preview, it is hard to tell whether the proposed trajectory will fail before recovery becomes necessary. Once operators take over, they must create an alternative motion themselves, which can overwrite useful parts of the policy's proposal. A corrective interface should instead show the future action chunk before execution, let operators edit only the faulty portion without continuous takeover, and retain the correspondence between the original and corrected actions.

We introduce \sys{}, an augmented-reality human-in-the-loop correction system that makes the policy's short-horizon proposal visible and editable (Fig.~\ref{fig:teaser}). After each policy inference, \sys{} renders the active action chunk as a spatially registered, time-ordered Cartesian end-effector trajectory, exposing position, orientation and gripper motion. Upon an anticipated error, it holds robot execution and inference while the operator intervenes by dragging a future waypoint. Anchored interpolation propagates the local offset while preserving the executed prefix; confirmation executes the corrected suffix before normal inference resumes. Preview thus supports \emph{when} to intervene, while spatial editing supports \emph{how} to correct without generating a full alternative trajectory. Direct dragging offers an intuitive intervention alternative to costly, specialized teleoperation devices that require operator training. Because editing starts from the policy-generated chunk, the correction can remain a local perturbation that retains useful proposed motion and focuses supervision on the failure. We implement \sys{} with a commercial Meta Quest~3 headset; its Cartesian representation is not tied to a robot-specific teleoperation device and offers potential for cross-embodiment deployment.

Each intervention produces two complementary forms of supervision data. First, spatial editing changes the policy-generated action chunk locally rather than replacing it with a new trajectory. When local edits suffice to correct a failure, retaining the original proposal limits unnecessary changes in the adaptation targets. These executed corrections provide targeted supervision for data-efficient policy FT. Second, the recorded original--corrected action pairs directly supervise a compact residual predictor over a frozen base policy. Thus, the same edits support parameter-efficient adaptation without retraining the full policy.

Across three real-robot tasks, including long-horizon and precise manipulation tasks, \sys{} raises mean task success from 10.6\% for the base policies to 91.9\% with \sys{} + FT and 85.3\% with \sys{} + Residual within two update rounds.

Our work contributes (i) a policy-aware AR interface that previews active action chunks and enables sparse, waypoint-level edits before execution, supported by an analysis of intervention timing and correction locality; (ii) a policy-anchored pipeline that turns each edit into executed corrections for data-efficient policy FT and aligned original--corrected action pairs for parameter-efficient, frozen-base residual adaptation; and (iii) a three-task real-robot evaluation showing that \sys{} + FT improves mean task success by 15.6 percentage points over conventional teleoperation-takeover DAgger under matched intervention-episode budgets.

\section{Related Work}
\subsection{Addressing Distribution Shift in Imitation Learning}
Behavior cloning can suffer from covariate shift when the learned policy's state distribution at deployment differs from the expert distribution used for training~\cite{ross2011dagger}. Approaches to this mismatch include adversarial policy interaction, learner-like demonstration perturbation, and data-quality or error-monitoring mechanisms~\cite{ho2016gail,laskey2017dart,belkhale2023data,wong2022error}. DAgger instead obtains expert labels at learner-visited states and aggregates them across updates~\cite{ross2011dagger}. These approaches motivate \sys{}'s focus on obtaining useful supervision during policy execution, where the robot's particular errors become observable.

Several methods improve how policies learn from correction data. IWR prioritizes intervention bottlenecks~\cite{mandlekar2020iwr}, while Sirius reweights deployment segments~\cite{liu2022robot}; other methods augment correction data or combine interventions with reinforcement or preference learning~\cite{hoque2024intervengen,luo2024precise,chen2025fdpp}. Gated autonomy and rewind--refine collection further reduce the effort required to obtain corrective demonstrations~\cite{mandlekar2023human,wang2025genie}. CR-DAgger learns residual corrections~\cite{xu2025crdagger}, while Set-Supervised Diffusion Policy learns from original and corrected action chunks~\cite{li2026setsupervised}. These algorithmic advances still depend on the operator's judgment and corrective actions. \sys{} takes a complementary perspective: preview and spatial editing support correction quality during collection, yielding executed action labels and aligned original--corrected action pairs for FT and residual learning.

\subsection{Interactive Systems for Human Corrections}
Human-gated corrections provide useful supervision for robot learning~\cite{kelly2019hg,mandlekar2020iwr}, motivating better collection systems. ThriftyDAgger schedules assistance using novelty and risk~\cite{hoque2022thrifty}; ARMADA combines failure detection, shared control and adaptive rewinding~\cite{yu2025armada}. Other systems use runtime monitoring, uncertainty signals, or visual anomaly analysis to trigger help or recovery~\cite{liu2024model,agia2024unpacking,xu2025can,sinha2024real,lu2025robofac}. Sirius discounts problematic pre-intervention data~\cite{liu2022robot}. These mechanisms address timing or its consequences, but jointly supporting \emph{when} to intervene and \emph{how} to correct in readily deployable interfaces remains challenging. \sys{} combines spatial preview and future-waypoint editing through a commodity headset and controller to support both decisions.

Shared autonomy couples human input with autonomous assistance during execution and data collection~\cite{javdani2015shared,yoneda2023noise,luo2024hajl,wu2025robocopilot}. Related policy-steering methods guide action generation or selection using human feedback, predicted outcomes, or value estimates~\cite{wang2024inference,wu2025foresight,nakamoto2024steering}. Correction interfaces enable compliant physical interaction or visual teleoperation~\cite{xu2025crdagger,kasaei2024vital}, while AR feedback and smartphone policy previews further guide demonstration collection~\cite{chen2024arcap,fang2026robopocket}. \sys{} focuses on spatially editing the robot's active policy trajectory: a registered 3-D overlay exposes policy intent directly in the workspace, and operators edit its future waypoints in place. This Cartesian interface requires no dedicated kinesthetic hardware or force inputs and supports future deployment across robot embodiments.

\section{Preliminaries}
\label{sec:preliminaries}
\subsection{Problem Formulation}
We consider a finite-horizon robot control problem with horizon $T$, initial distribution $\rho_0$, transition kernel $P(x_{t+1}\mid x_t,a_t)$, and costs $c_t(x,a)\in[0,1]$. The Markov analysis state $x_t$ includes the physical state, time, and controller memory; the policy receives only observation histories.

The policy is initialized from offline demonstrations $\mathcal D_0$ and adapted through human corrections. Given observation history $O_g$ and sampling noise $\xi$, it generates an action chunk
\begin{equation}
B=\pi_\theta(O_g;\xi)=[b_0,\ldots,b_{H-1}],
\label{eq:proposal}
\end{equation}
where $b_i=(p_i,R_i,g_i)$ contains Cartesian position, orientation, and gripper width, and $H$ is the prediction horizon. The chunk generator $\pi_\theta$ and its execution rule induce the physical-step controller $\pi$, with $a_t\sim\pi(\cdot\mid x_t)$. Adaptation aims to reduce
\begin{equation}
J(\pi)=\mathbb E_\pi\!\left[\sum_{t=0}^{T-1}c_t(x_t,a_t)\right].
\label{eq:task_cost}
\end{equation}
Human corrections supply targets for a supervised surrogate loss; learning does not require access to $c_t$.

An intervention edits the proposal $B$ into $E$ from execution anchor $j$, correcting the anticipated error while retaining useful motion. Let $O_e$ denote the editing/execution-boundary observation history. Prefix execution can make $O_e\ne O_g$; editing holds the robot and scene fixed. We record executed human-labeled actions and paired data $(O_g,O_e,B,E,j)$.

\subsection{Policy Adaptation from Corrections}
DAgger aggregates supervision collected during learner execution~\cite{ross2011dagger,kelly2019hg}. Let $\mathcal D_r$ contain round-$r$ corrections and $\mathcal D_{\leq r}$ their accumulated training mixture with $\mathcal D_0$. Supervised FT takes the form
\begin{equation}
\theta_{r+1}\in\arg\min_\theta\;
\mathbb E_{(O,A,m)\sim\mathcal D_{\leq r}}
\ell_{\mathrm{sup}}(\theta;O,A,m),
\label{eq:supervised_adaptation}
\end{equation}
Here $O$ is an observation history, $A$ is its target action window from demonstrations or executed corrections, and $m$ selects supervised action positions.

Residual adaptation instead keeps the base parameters $\theta_0$ fixed and learns a correction $r_\phi$ from the original--corrected action pairs:
\begin{equation}
\begin{aligned}
\mathcal L_{\mathrm{res}}(\phi)
&=\mathbb E\,\ell_{\Delta}\!\left(r_\phi(O_e,\bar B),
\bar E\ominus\bar B;v\right),\\
\widehat E&=\bar B\oplus r_\phi(O_e,\bar B).
\end{aligned}
\label{eq:residual_adaptation}
\end{equation}
The expectation is over recorded pairs aligned to the execution boundary. Here $\bar B,\bar E$ are the active suffixes, $v$ masks padding, and $\ominus,\oplus$ denote geometric difference and composition. The same interaction supports direct and residual supervision. Method specifies the editing operation, alignment, and training losses.

\section{Method}
\label{sec:method}
Our design follows two principles: intervene before harmful actions execute, and correct anticipated errors with minimal changes to useful proposed motion. We first state their analytical basis, then describe how trajectory preview and spatial editing support \emph{when} to intervene and \emph{how} to correct. Proofs are given in Appendix~\ref{app:theory}.

\textbf{Timely correction.}
Let $\pi^\star$ be a reference corrective controller, with remaining costs $V_t^\star(x)$ and $Q_t^\star(x,a)$, and define the learner's disadvantage
\begin{equation}
A_t^\star(x,\pi)=\mathbb E_{a\sim\pi(\cdot\mid x)}Q_t^\star(x,a)-V_t^\star(x).
\label{eq:disadvantage}
\end{equation}
\begin{proposition}[Cost of delayed correction]
\label{prop:timing}
Let $\tau\leq\tau'\leq T$ be stopping times on a common learner rollout, based on information available before each action executes. Controller $\pi^{[\tau]}$ follows $\pi$ before $\tau$ and the same reference $\pi^\star$ thereafter. Then
\begin{equation}
\begin{aligned}
J(\pi^{[\tau']})-J(\pi^{[\tau]})
=\mathbb E_\pi\!\left[\sum_{t=\tau}^{\tau'-1}A_t^\star(x_t,\pi)\right].
\end{aligned}
\label{eq:timing}
\end{equation}
If the expected sum is positive, delaying correction strictly increases task cost.
\end{proposition}
The cost of waiting depends on the actions executed while waiting. Preview exposes these pending actions so the operator can correct a harmful approach before it becomes a failed grasp, collision, or recovery. Timeliness concerns this execution boundary, rather than editing duration alone.

\textbf{Local correction relative to the proposal.}
Let $z(C)$ be normalized local action coordinates for a chunk $C$. For original--corrected action pairs from the same collection contexts, define $\Delta=z(E)-z(B)$ and $\varepsilon^2=\mathbb E\|\Delta\|^2$. The recorded correspondence connects correction size to both supervision shift and its learning effect.
\begin{proposition}[Locality of corrective supervision]
\label{prop:locality}
Let $\mu_B,\mu_E$ be the laws of $z(B),z(E)$ with finite second moments. Their Wasserstein distance satisfies
\begin{equation}
W_2(\mu_B,\mu_E)\leq\varepsilon.
\label{eq:transport_bound}
\end{equation}
Consider one gradient step of size $\eta$ for a squared-loss predictor $f_\theta$, using the same inputs and initialization $\theta_0$ with either original or corrected targets. If its parameter Jacobian at $\theta_0$ has operator norm at most $G$ on these inputs, and its output is locally $K$-Lipschitz in parameters on retained contexts, the resulting updates obey
\begin{equation}
\begin{aligned}
\|\theta_E^+-\theta_B^+\|&\leq\eta G\varepsilon,\\
R_{\mathrm{keep}}&\leq K^2\eta^2G^2\varepsilon^2,
\end{aligned}
\label{eq:update_bound}
\end{equation}
where $R_{\mathrm{keep}}$ is the mean squared output difference between the two updated predictors on retained task contexts.
\end{proposition}
Both bounds depend on the paired correction size. When the original-target objective is stationary, $\theta_B^+=\theta_0$, and $R_{\mathrm{keep}}$ measures drift from the original predictor. This local supervised-learning analysis motivates reducing unnecessary target changes while still correcting the anticipated error. Spatial editing provides the original proposal as the reference for doing so.

\subsection{Policy-Aware Spatial Correction with \sys{}}
\begin{figure}[t]
\centering
\includegraphics[width=\columnwidth]{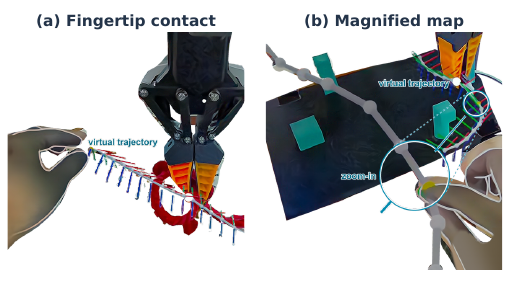}
\caption{\sys{} waypoint selection in real AR views. (a) Fingertip contact selects a nearby point on the displayed trajectory. (b) The magnified map makes distant intermediate waypoints accessible.}
\label{fig:interface}
\end{figure}

The first requirement is to make the policy's intended motion inspectable. We visualize the actual action chunk $B$ in Eq.~\ref{eq:proposal}, preserving its generation context $O_g$. A calibrated rigid transform registers these poses with the headset's spatial frame. \sys{} displays the trajectory as points and links, virtual grippers, or both; the two representations can be toggled independently (Fig.~\ref{fig:interface}). The path reveals approach geometry, while virtual grippers expose orientation and opening. Both remain attached to the same physical workspace as the operator changes viewpoint.

\begin{figure}[t]
\centering
\includegraphics[width=\columnwidth]{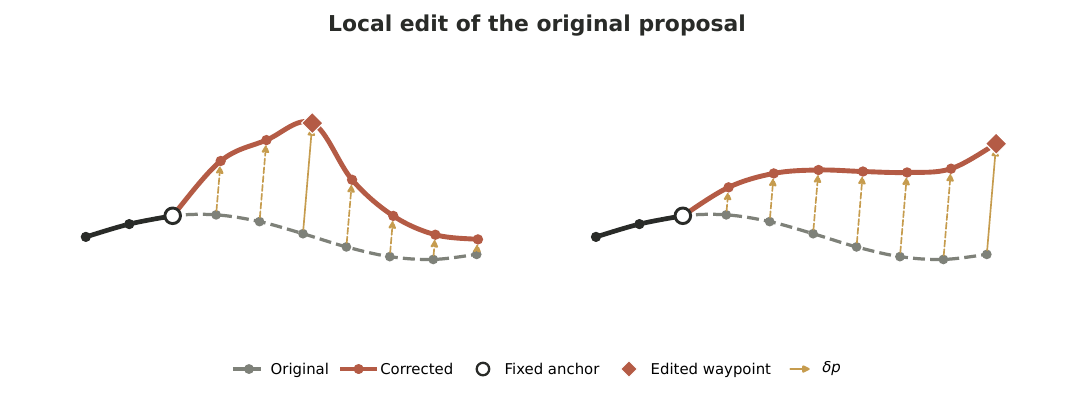}
\caption{Local editing of the original proposal. The left panel illustrates an intermediate waypoint edit and the right panel endpoint editing. The executed prefix remains fixed; the selected edited waypoint is marked by a solid $\delta p$ arrow, while the other weighted changes are dashed. Geometry is illustrative.}
\label{fig:interpolation}
\end{figure}

Inspection must lead to an edit that respects motion already executed (Fig.~\ref{fig:interpolation}). Suppose the robot has reached anchor $j$ and the operator moves a future waypoint $k>j$ by position offset $\delta p$ and rotation-vector offset $\delta r$. \sys{} applies exponentially weighted offsets to the original poses:
\begin{equation}
w_i=\begin{cases}
0, & i\leq j,\\
1-e^{-\lambda(i-j)/(k-j)}, & j<i<k,\\
1, & i=k,\\
e^{-\lambda(i-k)/(H-1-k)}, & k<i<H.
\end{cases}
\label{eq:weights}
\end{equation}
Here $\lambda>0$ controls the weighting, and the last branch is absent for endpoint editing ($k=H-1$). Both position and rotation use the same exponential weight:
\begin{equation}
\begin{aligned}
\delta p_i&=w_i\delta p, & \delta r_i&=w_i\delta r,\\
p'_i&=p_i+\delta p_i, & R'_i&=\operatorname{Exp}(\delta r_i)R_i,
\end{aligned}
\label{eq:pose_edit}
\end{equation}
where $\operatorname{Exp}$ maps the weighted rotation vector to $\mathrm{SO}(3)$. These weighted changes are added to the original positions and composed with the original orientations. The executed prefix receives zero offset and $k$ receives the full edit. After $k$, the influence decays exponentially; an unselected endpoint retains weight $e^{-\lambda}$ and can move. Gripper-width edits are applied separately to the active suffix.

For one position edit, the squared proposal change is $\sum_i\|p'_i-p_i\|^2=\|\delta p\|^2\sum_iw_i^2$. The operator therefore controls a proposal-relative change while the executed prefix remains fixed, implementing the locality principle of Proposition~\ref{prop:locality}.

Applying this edit requires access to the intended waypoint despite workspace obstacles and limited reach. \sys{} offers direct fingertip contact for nearby points, automatic endpoint selection when only the destination needs adjustment, and a magnified trajectory map for selecting remote intermediate points (Fig.~\ref{fig:interface}). Dragging a point on the map transfers its pose change to the original trajectory; the mapping frame is fixed during the drag. These alternatives provide access to the same editing operation in different working positions.

\sys{} holds execution and inference during editing. The robot and scene must remain unchanged, preserving the observation from edit onset until execution resumes. Figure~\ref{fig:teaser}(a) illustrates how the operator uses the virtual trajectory to anticipate an impending failure, pauses policy inference, and edits the planned motion. The recorder retains each original--corrected action pair $(B,E)$ and anchor $j$; conversion removes the static pause to form a continuous observation--action timeline. We denote the observation history at this frozen editing boundary by $O_e$. Any difference from generation history $O_g$ arises from prefix execution \emph{before} editing. Confirmation executes the corrected suffix before normal inference resumes.

\subsection{Policy Adaptation from Human Corrections}
For FT, we train a U-Net Diffusion Policy~\cite{chi2023diffusion} on offline demonstrations $\mathcal D_0$ and executed corrections $\mathcal D_1,\ldots,\mathcal D_r$. A categorical sampler sets the mixture independently of buffer size~\cite{ball2023rlpd}.

\begin{figure}[!t]
\centering
\includegraphics[width=\columnwidth]{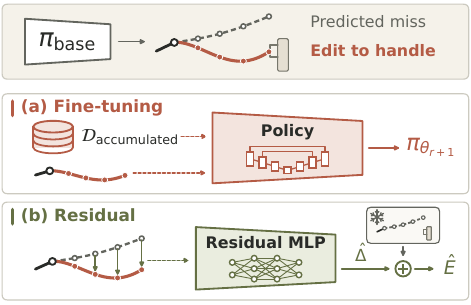}
\caption{Two routes for policy adaptation. Each uses a different training target from the same online correction segment. (a) FT uses the executed actions as targets for masked denoising, alongside offline demonstrations and earlier corrections, to learn the next rollout policy $\pi_{\theta_{r+1}}$. (b) The residual MLP learns waypoint offsets between the aligned original and corrected plans using masked Huber loss. At deployment, its predicted offsets are composed with the frozen base plan (snowflake) to produce the corrected chunk $\widehat E$.}
\label{fig:residual}
\end{figure}

An online sample starts in a human-correction interval, but its prediction horizon may extend into later autonomous actions. We retain its leading human-labeled targets using $m_{si}=\prod_{\ell=0}^{i}h_{s\ell}$, where $h_{s\ell}$ indicates a human-labeled action. The first autonomous action ends supervision for that chunk. Offline demonstrations use all-one masks. The denoising objective is
\begin{equation}
\mathcal L_{\mathrm{FT}}=
\frac{\sum_{s\in\mathcal B}\sum_i m_{si}
\|f_\theta(A_s^\tau,O_s,\tau)_i-y_{si}^\tau\|_2^2}
{d_a\sum_{s\in\mathcal B}\sum_i m_{si}},
\label{eq:ft}
\end{equation}
where $y_s^\tau$ is the configured diffusion target, $d_a$ the action dimension, and the denominator is clamped away from zero. This retains short correction intervals without treating subsequent autonomous actions as human supervision.

The original--corrected action pairs instantiate the residual supervision in Eq.~\ref{eq:residual_adaptation} (Fig.~\ref{fig:residual}). Since corrections begin at different points in their source chunks, we left-align the active suffix:
\begin{equation}
\bar B_i=B_{j+i},\quad \bar E_i=E_{j+i},\quad v_i=\mathbf1[i<H-j].
\label{eq:alignment}
\end{equation}
The remaining positions are padded and masked. Index zero now denotes the execution boundary rather than the plan's generation time. Conditioning on $O_e$ aligns the current observation with that boundary, while $\bar B$ preserves the proposal actually edited. A chunk residual predictor $r_\phi(O_e,\bar B)$ jointly estimates the valid sequence of geometric corrections
\begin{equation}
\Delta_i^*=\big[p_i^{\bar E}-p_i^{\bar B},\;
\operatorname{Log}(R_i^{\bar E}(R_i^{\bar B})^\top),\;
g_i^{\bar E}-g_i^{\bar B}\big].
\label{eq:residual_target}
\end{equation}
For prediction $(\widehat{\delta p}_i,\widehat{\delta r}_i,\widehat{\delta g}_i)$, the corrected command is $(p_i^{\bar B}+\widehat{\delta p}_i,\operatorname{Exp}(\widehat{\delta r}_i)R_i^{\bar B},g_i^{\bar B}+\widehat{\delta g}_i)$. We train with masked Huber loss and freeze the base policy and its observation encoder. The remaining recipe combines ambiguous-zero filtering and geometrically filtered resampling of the frozen base at each correction observation to reuse its edited target. Each residual modifies the immutable base proposal; corrections do not recursively accumulate.

\section{Experiments}
\subsection{Experimental Setup}
\begin{figure*}[t]
\centering
\includegraphics[width=\textwidth]{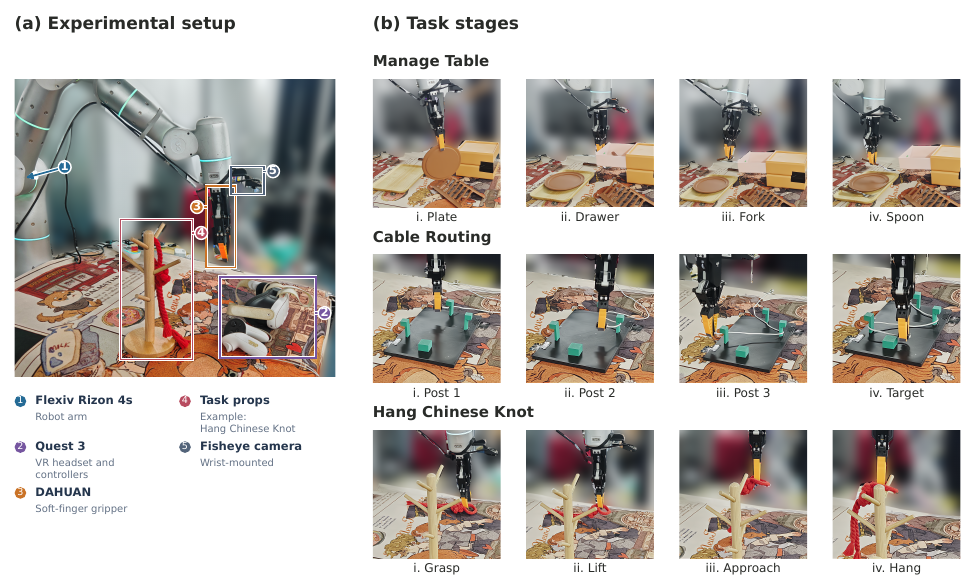}
\caption{Experimental setup and task stages. Left: the numbered annotations identify the robot arm, headset and controllers, gripper, task props, and wrist camera. Right: four stages of Manage Table, Cable Routing, and Hang Chinese Knot, arranged by row.}
\label{fig:setup}
\end{figure*}

\textbf{Hardware and tasks.}
We use a Flexiv Rizon~4s arm with a gripper offering a 0--145~mm opening range and a 35--105~N gripping-force range. A wrist-mounted LRCP USB3.0 fisheye camera captures $1600\times1200$ images at 25~Hz, and a Meta Quest~3 headset provides the AR interface. Figure~\ref{fig:setup} shows the setup and stages of the three tasks, which span sequential manipulation, deformable-object handling and precise placement.

\emph{Manage Table} requires placing a plate, fork and spoon in order on a small table. The plate begins in a rack and the fork in a closed drawer. Offline collection uses three arrangements, five initial end-effector poses and seven demonstrations per combination, totaling 105 episodes. \emph{Cable Routing} requires grasping a cable, passing three open-sided posts in sequence and placing its end at a target; 15 demonstrations at each of three board placements give 45 episodes. \emph{Hang Chinese Knot} requires grasping the knot's upper loop and placing it over a designated branch of a stand. Two stand placements, two initial poses and 15 demonstrations per combination give 60 episodes. Offline demonstrations are collected through headset teleoperation.

\textbf{Comparison and data budgets.}
We compare \emph{\sys{} + FT} with two takeover-based adaptations: \emph{HG-DAgger}~\cite{kelly2019hg}, using teleop takeover and FT, and \emph{Sirius}~\cite{liu2022robot}, using intervention-based deployment-data weighting. Both are implemented with a Diffusion Policy backbone. \emph{\sys{} + Residual} uses the same interface and the residual design above.

Each task starts from a shared base policy and undergoes two correction rounds. Per-round HITL budgets are matched across methods: 30 episodes each for Manage Table and Cable Routing, and 20 for Hang Chinese Knot. Evaluation uses 60 ($3\times5\times4$), 60 ($3\times20$), and 40 ($2\times2\times10$) rollouts for these tasks, respectively.

\textbf{Metrics.}
Overall success is the fraction of rollouts completing the task. For intermediate progress, the supplied rubric assigns ordinal scores from 0 to 10 for Manage Table and 0 to 5 for Cable Routing. Table stages track plate handling, drawer opening, fork transfer and spoon transfer; cable stages track grasping, passage around each post and final placement. Knot hanging is scored as 0 or 1. We report success curves and use mean task-progress scores to interpret partial completion.

We organize the evaluation around three questions:
\par\noindent\emph{Q1: Does \sys{} improve task success and execution quality after policy adaptation?}
\par\noindent\emph{Q2: Which properties of \sys{}'s correction data help explain these improvements?}
\par\noindent\emph{Q3: Can \sys{} improve data efficiency while reducing the number of parameters trained during adaptation?}
\par\noindent
We conclude with ablations of the interaction and learning choices.

\subsection{Q1: \sys{} Improves Policy Performance}
\begin{figure*}[t]
\centering
\includegraphics[width=\textwidth]{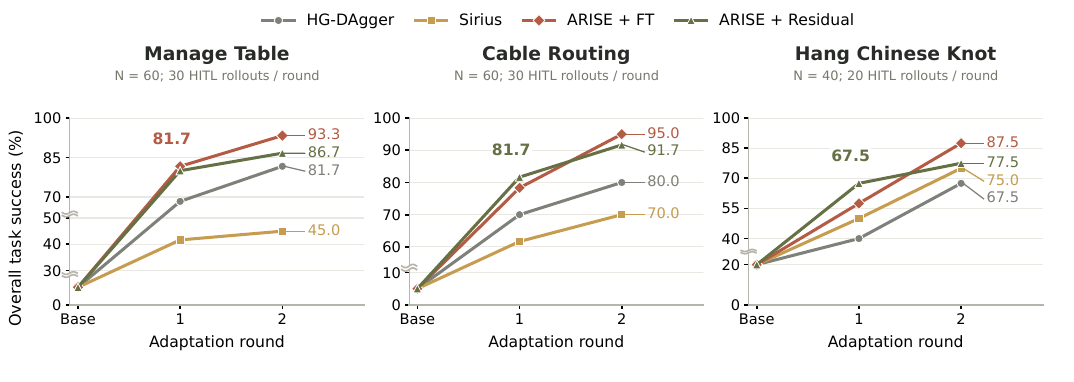}
\caption{Task success over two adaptation rounds. Each point uses 60/60/40 Table/Cable/Knot rollouts under matched per-task episode budgets. Wavy marks indicate omitted unmeasured success ranges; scales are uniform within each retained band.}
\label{fig:results}
\end{figure*}

\textbf{Consistent gains with FT.}
Figure~\ref{fig:results} compares task success over two correction rounds. The shared base policies succeed in 4/60 Manage Table, 3/60 Cable Routing and 8/40 Hang Chinese Knot rollouts. \sys{} + FT exceeds both HG-DAgger and Sirius at \emph{each round on every task}. After round two, it reaches 93.3\% (56/60), 95.0\% (57/60) and 87.5\% (35/40), respectively. The strongest takeover baseline reaches 81.7\%, 80.0\% and 75.0\%, giving margins of 11.7, 15.0 and 12.5 percentage points. Mean progress also improves: \sys{} + FT reaches 9.33/10 on Table and 4.88/5 on Cable, compared with HG-DAgger's 8.35/10 and 4.72/5.

The second FT round corrects failures that persisted after round one, such as excessive height at Cable's third post and errors in Table's plate grasps or action ordering. The resulting improvement is consistent with DAgger's iterative coverage of learner-visited states and with an interface that makes the particular planned error available for editing.

\textbf{Residual adaptation is strongest early.}
\sys{} + Residual gives the best first-round result on Cable and Knot: 81.7\% and 67.5\%, versus 78.3\% and 57.5\% for \sys{} + FT. On Table it reaches 80.0\%, close to the 81.7\% from \sys{} + FT. Learning the difference between an attempted plan and its edit supplies a focused target for correcting local errors.

Residual reaches 86.7\%, 91.7\% and 77.5\% at round two, exceeding both takeover baselines. Its gains of 6.7, 10.0 and 10.0 points are smaller than the FT gains of 11.7, 16.7 and 30.0 points. Each residual round learns a total correction relative to the same frozen base, rather than adding a new module. As new failure patterns emerge, one compact predictor must accommodate both previously learned corrections and new recovery behaviors. Limited capacity and interference between these targets may therefore constrain further improvement, even when the initial local corrections are learned effectively.

\Needspace{3\baselineskip}
\textbf{Long-horizon failures expose supervision ambiguity.}
Sirius trails the other adaptation methods on Manage Table and Cable Routing (Fig.~\ref{fig:results}). The rollout results show that Sirius learns recovery patterns but also exhibits hesitant gripper closure and grasping or placement regressions on the longer tasks. Its pre-intervention window~\cite{liu2022robot} discounts preceding actions, but can miss errors when intervention is delayed. \sys{}'s action foresight enables correction of faulty future motion before execution. The contiguous action mask further excludes all autonomous targets from the online loss, avoiding reliance on a retrospective window to prevent conflicts with human corrections. Sirius's sensitivity to task-dependent intervention delays may therefore explain its lower success than \sys{} across the three tasks.

\sys{}'s advantages extend beyond higher task success. Comparing \sys{} + FT and HG-DAgger after one adaptation round, we find fewer retries across the three tasks and smoother motion on Manage Table.

\begin{figure}[t]
\centering
\includegraphics[width=\columnwidth]{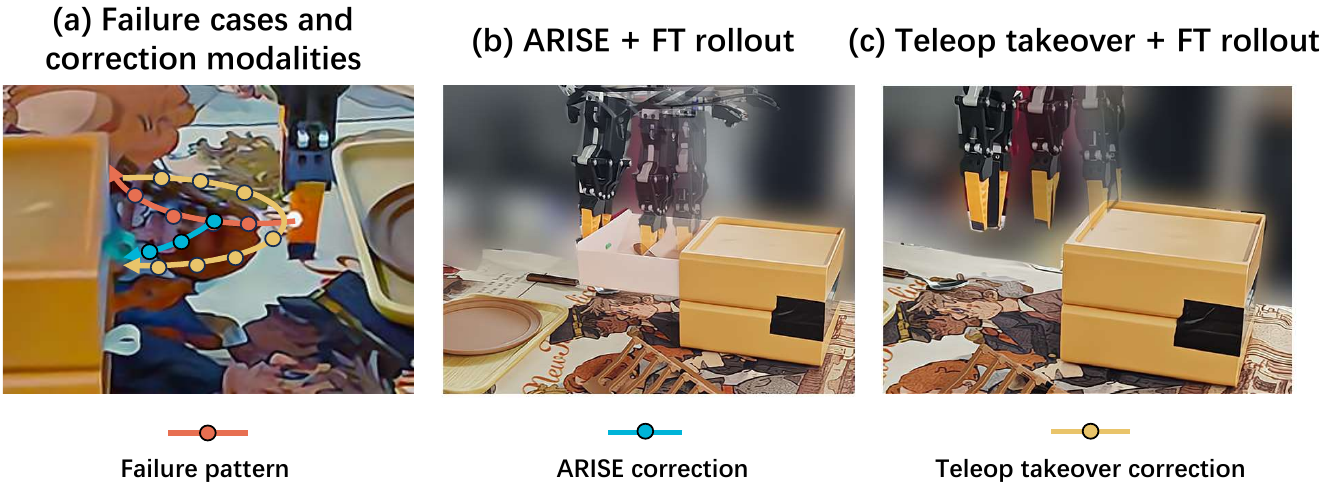}
\caption{Anticipatory correction and one-pass behavior at the drawer bottleneck. (a) A high approach misses the handle; \sys{} edits the anticipated contact path before execution, whereas teleop takeover provides a correction after the failed grasp. (b) A representative \sys{} + FT rollout opens the drawer on the first attempt. (c) A representative HG-DAgger rollout requires several retries. In (b) and (c), gripper overlays transition from transparent to opaque to show the temporal progression of each rollout.}
\label{fig:behavior_timing}
\end{figure}

\textbf{Fewer retries.}
One-pass rate is the fraction of \emph{successful} rollouts completed without a failed attempt followed by a retry. Table~\ref{tab:one_pass} reports one-pass rates across the three tasks, with \sys{} + FT higher in each task. HG-DAgger rollouts include repeated hanging attempts, collisions followed by rerouting, and repeated drawer or utensil grasps. Figure~\ref{fig:behavior_timing}(b,c) compares the resulting behavior at the same bottleneck.

\begin{table}[t]
\caption{One-pass rate after one FT round. Entries are percentages (\textbf{one-pass count / successful rollouts}).}
\label{tab:one_pass}
\centering\small
\begin{tabular}{lrr}
\toprule
Task & HG-DAgger & \sys{} + FT \\
\midrule
Manage Table & 26.7 (4/15) & 64.3 (9/14) \\
Cable Routing & 66.7 (10/15) & 93.3 (14/15) \\
Hang Chinese Knot & 75.0 (15/20) & 90.0 (18/20) \\
\bottomrule
\end{tabular}
\end{table}

\textbf{Smoother policy execution.}
On Manage Table, we evaluate 15 successful autonomous rollouts per method. We use RMS jerk for acceleration variation~\cite{hogan1984organizing}, path-normalized Log-DJ to account for duration and path length~\cite{balasubramanian2012robust}, and SPARC for intermittency in the speed spectrum~\cite{balasubramanian2015smoothness}. Lower RMS jerk and Log-DJ, and SPARC closer to zero, indicate smoother motion. Angular velocity uses $\mathrm{SO}(3)$ logarithms.

\begin{figure}[t]
\centering
\includegraphics[width=\columnwidth]{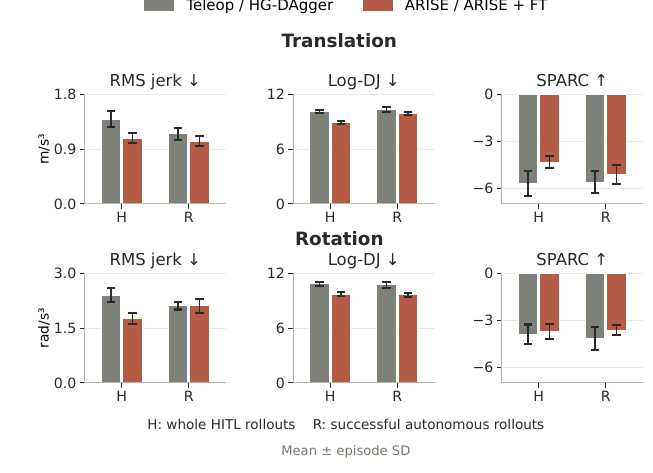}
\caption{Manage Table smoothness. Bars show means with episode SDs for HITL rollouts (H: whole collection episodes containing autonomous and human-corrected motion) and autonomous rollouts (R: 15 successful trajectories per method). Jerk units differ for translation and rotation; Log-DJ and SPARC are dimensionless. Arrows indicate the smoother direction.}
\label{fig:smoothness}
\end{figure}

The autonomous-rollout results in Fig.~\ref{fig:smoothness} show 10.2\% lower translational RMS jerk for the \sys{} + FT policy (1.034 versus 1.151), lower translation/rotation Log-DJ (9.904/9.666 versus 10.324/10.776), and higher SPARC in both components.

\begin{figure}[t]
\centering
\includegraphics[width=\columnwidth]{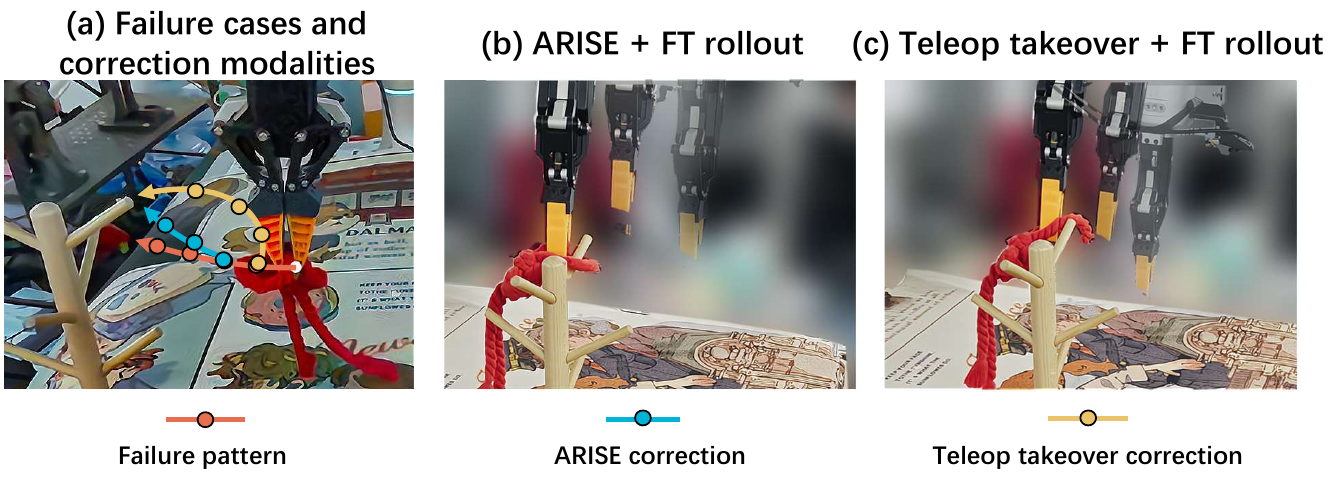}
\caption{Local correction and policy behavior at the knot-hanging bottleneck. (a) The failure trajectory and corrections collected with \sys{} and teleop takeover illustrate how spatial editing can change the failing portion of a proposed motion while retaining its useful approach. (b) A representative \sys{} + FT rollout hangs the knot successfully. (c) A representative HG-DAgger rollout does not correct this failure pattern and does not complete the task. In (b) and (c), gripper overlays transition from transparent to opaque to show the temporal progression of each rollout.}
\label{fig:behavior_retention}
\end{figure}

\textbf{Retaining previously effective motion.}
The rollout trajectories in Fig.~\ref{fig:behavior_retention}(b,c) contrast a successful \sys{} + FT knot-hanging rollout with an HG-DAgger rollout that does not complete the task. The \sys{} + FT example preserves useful parts of the approach while correcting the local failure. Q2 examines how editing relative to the policy's original proposal helps produce such corrections.

\subsection{Q2: \sys{} Collects Targeted, Smoother Corrections}
We examine the collected data to explain the behavior improvements in Q1: where corrections are made, how smoothly they are executed, and how they relate to the policy's original proposal.

\textbf{Anticipatory correction at task bottlenecks.}
Figure~\ref{fig:behavior_timing}(a) compares the intervention frames during collection. Action foresight lets the operator correct an impending error at a critical approach frame, before a missed grasp or collision creates an unfamiliar recovery state. The resulting labels can teach the policy how to pass the bottleneck directly, while delayed teleop takeover often supplies a recovery after the first attempt fails. This difference in the collected supervision is consistent with the higher one-pass rates and fewer retries reported in Q1.

\textbf{Smoother collected motion.}
We apply the same smoothness metrics to the HITL rollouts used for the first FT round. The HITL-rollout results in Fig.~\ref{fig:smoothness} show 22.7\% lower translational and 26.5\% lower angular RMS jerk with \sys{}, together with lower Log-DJ and higher SPARC in both components. These results connect smoother collected supervision to the smoother autonomous motion in Q1. Teleop takeover can introduce jitter and hesitation during control transfer, consistent with disturbances reported in CR-DAgger~\cite{xu2025crdagger}. \sys{} mitigates these disturbances by holding execution during editing and interpolating waypoint offsets along the future trajectory. Although blocking edits can introduce jitter when execution restarts, the recorded trajectories are smoother overall.

\textbf{Corrections relative to the original proposal.}
Figure~\ref{fig:behavior_retention}(a) qualitatively compares how much \sys{} and teleop takeover deviate from the original proposal when correcting local errors. The visible proposal provides a reference for retaining effective parts of a strategy: an operator can adjust clearance or grasp alignment while retaining an appropriate approach and destination. This may reduce unnecessary disagreement between corrective targets and previously useful behavior, helping explain the selective adaptation illustrated by the rollout trajectories in Q1.

\subsection{Q3: \sys{} Improves Data and Parameter Efficiency}
We assess efficiency by supervision volume and the number of parameters updated during adaptation.

\textbf{Data efficiency.}
\sys{} improves adapted-policy performance while collecting fewer correction samples under matched episode budgets. We compare the mean number of correction windows and supervised action targets per HITL rollout across all three tasks (Table~\ref{tab:sample_statistics}). A correction window is a complete 16-step training sample starting at a human-labeled frame. Supervised action targets are the human-labeled action positions retained by the contiguous action mask (Eq.~\ref{eq:ft}).

\begin{table}[t]
\caption{Mean supervision per HITL rollout. Teleop denotes teleop takeover. Action targets are supervised positions retained by the contiguous action mask.}
\label{tab:sample_statistics}
\centering\small
\begingroup\setlength{\tabcolsep}{3pt}
\begin{tabular}{lrr|rr}
\toprule
& \multicolumn{2}{c}{Correction windows} & \multicolumn{2}{c}{Action targets} \\
\cmidrule(lr){2-3}\cmidrule(lr){4-5}
Task & \multicolumn{1}{c}{\sys{}} & \multicolumn{1}{c}{Teleop} & \multicolumn{1}{c}{\sys{}} & \multicolumn{1}{c}{Teleop} \\
\midrule
Manage Table & 90.13 & 193.14 & 474.00 & 2303.95 \\
Cable Routing & 57.60 & 190.44 & 304.83 & 2285.47 \\
Hang Chinese Knot & 28.72 & 71.41 & 152.20 & 690.25 \\
\bottomrule
\end{tabular}
\endgroup
\end{table}

Teleop takeover collects $2.1$--$3.3\times$ as many correction windows and $4.5$--$7.5\times$ as many supervised action targets per HITL rollout as \sys{}. Together with the higher success rates in Q1 under matched episode budgets, these results demonstrate greater efficiency in the use of collected correction data: targeted bottleneck corrections support stronger adaptation with less supervision.

\textbf{Parameter efficiency.}
Residual adaptation substantially reduces the trainable update and training cost. On Cable Routing, the \sys{} + Residual training run completes in 17.1 minutes, compared with 11.93 hours for \sys{} + FT (Table~\ref{tab:training_cost}), a $41.9\times$ reduction under the respective schedules. The residual uses 4,200 optimization steps versus 81,199 for FT, combining fewer updates with lower average time per update. Dividing duration by step count gives 0.244 versus 0.529 seconds per step, a $2.17\times$ ratio.

\begin{table}[t]
\caption{Recorded training costs on Cable Routing. FT and Residual denote the two ARISE adaptation routes and use different schedules. Mean seconds per step equals total duration divided by updates. Residual storage is incremental.}
\label{tab:training_cost}
\centering\small
\begin{tabular}{lrr}
\toprule
Quantity & FT & Residual \\
\midrule
Updated parameters & 92.81M & 1.263M \\
Training steps & 81,199 & 4,200 \\
Training time & 11.93 h & 17.1 min \\
Mean s/step & 0.529 & 0.244 \\
Saved training state & 3.169 GB & 20.3 MB \\
\bottomrule
\end{tabular}
\end{table}

\Needspace{2\baselineskip}
Original--corrected action pairs support this efficiency: recorded original action chunks let residual optimization bypass the diffusion U-Net and train only the compact predictor using frozen observation features. The observation encoder is frozen in both routes. \sys{} + FT updates 92.81M U-Net parameters, whereas \sys{} + Residual updates 1.263M, about $73.5\times$ fewer. The incremental training checkpoint is 20.3 MB, compared with 3.169 GB for FT.

\subsection{Ablation Study}
We ablate the interface, supervision scope, and residual data representation. Cable Routing and Manage Table use 60 trials per condition, versus 40 for Hang Chinese Knot. The system comparison uses first-round results.

\begin{table}[t]
\caption{System ablation on Cable Routing, round 1. Each condition has 60 rollouts.}
\label{tab:system}
\centering\small
\begin{tabular}{lrr}
\toprule
Variant & Success (\%) & Score / 5 \\
\midrule
Teleop takeover & 70.0 & 4.15 \\
Teleop takeover + preview & 73.3 & 4.48 \\
\sys{}, endpoint only & 66.7 & 4.35 \\
\sys{}, full editing & 78.3 & 4.55 \\
\bottomrule
\end{tabular}
\end{table}

\textbf{Spatial preview and editing.}
Adding trajectory preview to teleop takeover increases success from 70.0\% to 73.3\% and mean progress from 4.15 to 4.48 (Table~\ref{tab:system}). Full editing reaches 78.3\% (47/60), improving on takeover with preview by another 5.0 points. These gains support both making the plan visible and allowing its geometry to be revised.

Endpoint-only editing obtains 66.7\%, below even takeover with preview. Cable Routing requires precise intermediate clearance across a long sequence of post passages. Moving only the endpoint can distort the approach around earlier posts and lead to unfamiliar states; the operator then repeatedly intervenes to repair the resulting path. Such repeated corrections were observed during collection. Intermediate editing instead targets local clearance through exponentially weighted offsets along the proposed path (Eq.~\ref{eq:weights}), achieving a success rate 11.7 percentage points higher than endpoint-only editing.

\begin{figure}[t]
\centering
\includegraphics[width=\columnwidth]{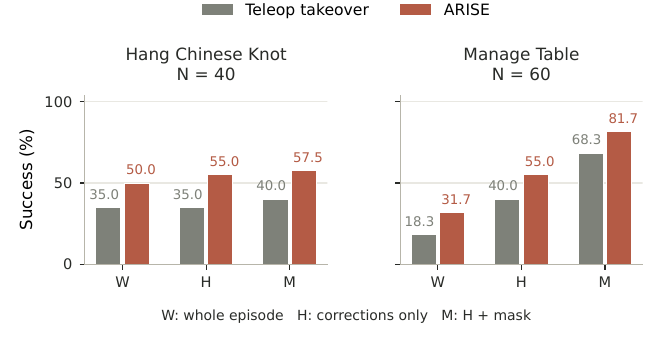}
\caption{Supervision scope and action masking. W/H/M denote categorical training choices, not iterations. Each bar uses 40 Knot or 60 Table rollouts; labels show success percentages.}
\label{fig:supervision}
\end{figure}

\Needspace{3\baselineskip}
\textbf{Supervision scope and action masking.}
Restricting supervision scope and applying action masking improve success on both tasks (Fig.~\ref{fig:supervision}). On Manage Table, sampling training windows from human-correction intervals raises takeover success from 18.3\% to 40.0\% and \sys{} success from 31.7\% to 55.0\%. Adding the contiguous action mask raises them further to 68.3\% and 81.7\%. On Hang Chinese Knot, the overall gains from whole-episode supervision to correction-only supervision with masking are smaller: takeover improves from 35.0\% to 40.0\%, and \sys{} from 50.0\% to 57.5\%.

Window selection concentrates sampling at intervention bottlenecks, and the action mask further excludes autonomous targets from supervision. The combined gain is larger on Manage Table (50.0 percentage points for either interface) than on Hang Chinese Knot (5.0 for takeover and 7.5 for \sys{}). This difference likely stems from Table's longer autonomous segments and delayed visibility of grasping errors; greater task complexity may also contribute.

\begin{figure}[t]
\centering
\includegraphics[width=\columnwidth]{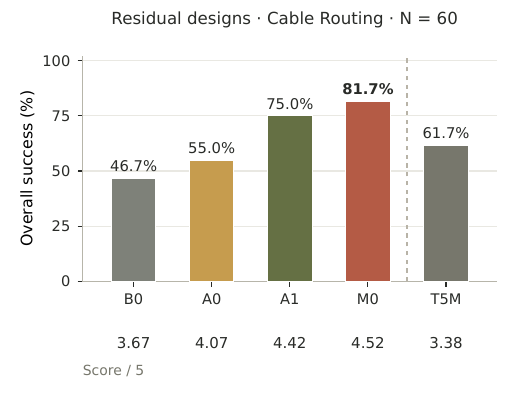}
\caption{Residual designs on Cable Routing ($N=60$). B0 is the recorded-chunk baseline; A0 adds zero filtering, A1 suffix alignment, and M0 base resampling. T5M is a separate step-level alternative. Bars show success; the right column gives mean progress.}
\label{fig:residual_ablation}
\end{figure}

\Needspace{3\baselineskip}
\textbf{Residual representation and supervision.}
We start from B0, a recorded-chunk residual baseline that directly regresses the difference between the edited and recorded base chunks at their original indices. It obtains 46.7\% (Fig.~\ref{fig:residual_ablation}). Filtering ambiguous zero-correction samples increases success to 55.0\% (A0), reducing contradictory supervision near interventions.

Active-suffix alignment gives the largest incremental gain, from 55.0\% to 75.0\% (A1). Most edits begin at chunk step four or later, so unaligned targets emphasize late positions while deployment requires correcting the next actions to execute. Left-aligning the suffix and conditioning on the execution-boundary observation (Eq.~\ref{eq:alignment}) resolves this mismatch.

Filtered base-plan resampling further improves success to 81.7\% (M0), consistent with exposing a shared edited target alongside multiple compatible base proposals. The step-level alternative T5M reaches 61.7\%, with progress 3.38 versus M0's 4.52. More frequent residual updates in T5M appear less well suited to \sys{}'s chunk-based correction supervision.

\section{Conclusion}
We presented \sys{}, an AR-based system that helps operators decide \emph{when} to intervene and \emph{how} to correct through action foresight and spatial editing, yielding executed corrections for FT and original--corrected action pairs for residual learning. Across three real-robot tasks, \sys{} improves success over takeover baselines within two update rounds and demonstrates greater data and parameter efficiency, with higher one-pass rates and smoother trajectories in targeted evaluations. \sys{} relies on mature commercial AR headsets; further optimization of computation and communication remains future work.

\clearpage
\bibliographystyle{template/icra_2027_official/bibtex/IEEEtran}
\bibliography{references}

\begin{thebibliography}{10}
\providecommand{\url}[1]{#1}
\csname url@rmstyle\endcsname
\providecommand{\newblock}{\relax}
\providecommand{\bibinfo}[2]{#2}
\providecommand\BIBentrySTDinterwordspacing{\spaceskip=0pt\relax}
\providecommand\BIBentryALTinterwordstretchfactor{4}
\providecommand\BIBentryALTinterwordspacing{\spaceskip=\fontdimen2\font plus
\BIBentryALTinterwordstretchfactor\fontdimen3\font minus
  \fontdimen4\font\relax}
\providecommand\BIBforeignlanguage[2]{{%
\expandafter\ifx\csname l@#1\endcsname\relax
\typeout{** WARNING: IEEEtran.bst: No hyphenation pattern has been}%
\typeout{** loaded for the language `#1'. Using the pattern for}%
\typeout{** the default language instead.}%
\else
\language=\csname l@#1\endcsname
\fi
#2}}

\bibitem{ross2011dagger}
S.~Ross, G.~J. Gordon, and J.~A. Bagnell, ``A reduction of imitation learning
  and structured prediction to no-regret online learning,'' in
  \emph{Proceedings of the International Conference on Artificial Intelligence
  and Statistics}, 2011.

\bibitem{kelly2019hg}
M.~Kelly, C.~Sidrane, K.~Driggs-Campbell, and M.~J. Kochenderfer, ``{HG-DAgger:
  Interactive Imitation Learning with Human Experts},'' in \emph{Proc. IEEE
  Int. Conf. Robot. Autom. (ICRA)}, 2019, pp. 8077--8083.

\bibitem{mandlekar2020iwr}
A.~Mandlekar, D.~Xu, R.~Mart{\'i}n-Mart{\'i}n, Y.~Zhu, L.~Fei-Fei, and
  S.~Savarese, ``Human-in-the-loop imitation learning using remote
  teleoperation,'' \emph{arXiv preprint arXiv:2012.06733}, 2020.

\bibitem{xu2025crdagger}
X.~Xu, Y.~Hou, Z.~Liu, and S.~Song, ``{Compliant Residual DAgger: Improving
  Real-World Contact-Rich Manipulation with Human Corrections},'' in \emph{Adv.
  Neural Inf. Process. Syst. (NeurIPS)}, vol.~38, 2025, pp. 139\,559--139\,581.

\bibitem{ho2016gail}
J.~Ho and S.~Ermon, ``Generative adversarial imitation learning,'' in
  \emph{Advances in Neural Information Processing Systems}, vol.~29, 2016.

\bibitem{laskey2017dart}
M.~Laskey, J.~Lee, R.~Fox, A.~Dragan, and K.~Goldberg, ``{DART}: Noise
  injection for robust imitation learning,'' in \emph{Proceedings of the 1st
  Annual Conference on Robot Learning}, ser. Proceedings of Machine Learning
  Research, vol.~78, 2017, pp. 143--156.

\bibitem{belkhale2023data}
S.~Belkhale, Y.~Cui, and D.~Sadigh, ``Data quality in imitation learning,''
  \emph{Advances in neural information processing systems}, vol.~36, pp.
  80\,375--80\,395, 2023.

\bibitem{wong2022error}
J.~Wong, A.~Tung, A.~Kurenkov, A.~Mandlekar, L.~Fei-Fei, S.~Savarese, and
  R.~Mart{\'\i}n-Mart{\'\i}n, ``Error-aware imitation learning from
  teleoperation data for mobile manipulation,'' in \emph{Proceedings of the 5th
  Conference on Robot Learning}, ser. Proceedings of Machine Learning Research,
  vol. 164, 2022, pp. 1367--1378.

\bibitem{liu2022robot}
H.~Liu, S.~Nasiriany, L.~Zhang, Z.~Bao, and Y.~Zhu, ``{Robot Learning on the
  Job: Human-in-the-Loop Autonomy and Learning During Deployment},'' in
  \emph{Proc. Robot. Sci. Syst. (RSS)}, 2023.

\bibitem{hoque2024intervengen}
R.~Hoque, A.~Mandlekar, C.~Garrett, K.~Goldberg, and D.~Fox, ``{IntervenGen:
  Interventional Data Generation for Robust and Data-Efficient Robot Imitation
  Learning},'' in \emph{Proc. IEEE/RSJ Int. Conf. Intell. Robots Syst. (IROS)},
  2024, pp. 2840--2846.

\bibitem{luo2024precise}
J.~Luo, C.~Xu, J.~Wu, and S.~Levine, ``Precise and dexterous robotic
  manipulation via human-in-the-loop reinforcement learning,'' \emph{Science
  Robotics}, vol.~10, no. 105, p. eads5033, 2025.

\bibitem{chen2025fdpp}
Y.~Chen, D.~K. Jha, M.~Tomizuka, and D.~Romeres, ``{FDPP: Fine-Tune Diffusion
  Policy with Human Preference},'' in \emph{Proc. IEEE Int. Conf. Robot. Autom.
  (ICRA)}, 2025, pp. 12\,010--12\,016.

\bibitem{mandlekar2023human}
A.~Mandlekar, C.~R. Garrett, D.~Xu, and D.~Fox, ``Human-in-the-loop task and
  motion planning for imitation learning,'' in \emph{Conference on Robot
  Learning}, ser. Proceedings of Machine Learning Research, vol. 229, 2023, pp.
  3030--3060.

\bibitem{wang2025genie}
W.~Wang, J.~Song, C.~Liu, J.~Ma, S.~Feng, J.~Wang, Y.~Jiang, K.~Chen, S.~Zhan,
  Y.~Wang, \emph{et~al.}, ``Genie centurion: Accelerating scalable real-world
  robot training with human rewind-and-refine guidance,'' \emph{arXiv preprint
  arXiv:2505.18793}, 2025.

\bibitem{li2026setsupervised}
Z.~Li, G.~Chen, J.~Alonso-Mora, C.~Della~Santina, and J.~Kober,
  ``{Set-Supervised Diffusion Policy: Learning Action-Chunking Diffusion
  through Corrections},'' in \emph{Proc. Robot. Sci. Syst. (RSS)}, 2026.

\bibitem{hoque2022thrifty}
R.~Hoque, A.~Balakrishna, E.~Novoseller, A.~Wilcox, D.~S. Brown, and
  K.~Goldberg, ``{ThriftyDAgger}: Budget-aware novelty and risk gating for
  interactive imitation learning,'' in \emph{Proceedings of the 5th Conference
  on Robot Learning}, ser. Proceedings of Machine Learning Research, vol. 164,
  2022, pp. 598--608.

\bibitem{yu2025armada}
W.~Yu, J.~Lv, Z.~Ying, Y.~Jin, C.~Wen, and C.~Lu, ``{ARMADA}: Autonomous online
  failure detection and human shared control empower scalable real-world
  deployment and adaptation,'' \emph{arXiv preprint arXiv:2510.02298}, 2025.

\bibitem{liu2024model}
H.~Liu, S.~Dass, R.~Mart{\'\i}n-Mart{\'\i}n, and Y.~Zhu, ``Model-based runtime
  monitoring with interactive imitation learning,'' in \emph{2024 IEEE
  International Conference on Robotics and Automation (ICRA)}.\hskip 1em plus
  0.5em minus 0.4em\relax IEEE, 2024, pp. 4154--4161.

\bibitem{agia2024unpacking}
C.~Agia, R.~Sinha, J.~Yang, Z.~Cao, R.~Antonova, M.~Pavone, and J.~Bohg,
  ``Unpacking failure modes of generative policies: Runtime monitoring of
  consistency and progress,'' in \emph{Proceedings of the 8th Conference on
  Robot Learning}, ser. Proceedings of Machine Learning Research, vol. 270,
  2025, pp. 689--723.

\bibitem{xu2025can}
C.~Xu, T.~K. Nguyen, E.~Dixon, C.~Rodriguez, P.~Miller, R.~Lee, P.~Shah, R.~A.
  Ambrus, H.~Nishimura, and M.~Itkina, ``Can we detect failures without failure
  data? uncertainty-aware runtime failure detection for imitation learning
  policies,'' in \emph{Proceedings of Robotics: Science and Systems}, 2025.

\bibitem{sinha2024real}
R.~Sinha, A.~Elhafsi, C.~Agia, M.~Foutter, E.~Schmerling, and M.~Pavone,
  ``Real-time anomaly detection and reactive planning with large language
  models,'' in \emph{Proceedings of Robotics: Science and Systems}, 2024.

\bibitem{lu2025robofac}
W.~Lu, M.~Ye, Z.~Ye, R.~Tao, S.~Yang, and B.~Zhao, ``{RoboFAC}: A comprehensive
  framework for robotic failure analysis and correction,'' \emph{arXiv preprint
  arXiv:2505.12224v1}, 2025.

\bibitem{javdani2015shared}
S.~Javdani, S.~Srinivasa, and A.~Bagnell, ``{Shared Autonomy via Hindsight
  Optimization},'' in \emph{Proc. Robot. Sci. Syst. (RSS)}, 2015.

\bibitem{yoneda2023noise}
T.~Yoneda, L.~Sun, G.~Yang, B.~C. Stadie, and M.~R. Walter, ``To the noise and
  back: Diffusion for shared autonomy,'' in \emph{Proceedings of Robotics:
  Science and Systems}, 2023.

\bibitem{luo2024hajl}
S.~Luo, Q.~Peng, J.~Lv, K.~Hong, K.~R. Driggs-Campbell, C.~Lu, and Y.-L. Li,
  ``{Human-Agent Joint Learning for Efficient Robot Manipulation Skill
  Acquisition},'' in \emph{Proc. IEEE Int. Conf. Robot. Autom. (ICRA)}, 2025,
  pp. 1370--1377.

\bibitem{wu2025robocopilot}
P.~Wu, Y.~Shentu, Q.~Liao, D.~Jin, M.~Guo, K.~Sreenath, X.~Lin, and P.~Abbeel,
  ``Robocopilot: Human-in-the-loop interactive imitation learning for robot
  manipulation,'' \emph{arXiv preprint arXiv:2503.07771}, 2025.

\bibitem{wang2024inference}
Y.~Wang, L.~Wang, Y.~Du, B.~Sundaralingam, X.~Yang, Y.-W. Chao,
  C.~Pérez-D’Arpino, D.~Fox, and J.~Shah, ``{Inference-Time Policy Steering
  Through Human Interactions},'' in \emph{Proc. IEEE Int. Conf. Robot. Autom.
  (ICRA)}, 2025, pp. 15\,626--15\,633.

\bibitem{wu2025foresight}
Y.~Wu, T.~Tian, G.~Swamy, and A.~Bajcsy, ``{From Foresight to Forethought:
  VLM-In-the-Loop Policy Steering via Latent Alignment},'' in \emph{Proc.
  Robot. Sci. Syst. (RSS)}, 2025.

\bibitem{nakamoto2024steering}
M.~Nakamoto, O.~Mees, A.~Kumar, and S.~Levine, ``Steering your generalists:
  Improving robotic foundation models via value guidance,'' in
  \emph{Proceedings of the 8th Conference on Robot Learning}, ser. Proceedings
  of Machine Learning Research, vol. 270, 2025, pp. 4996--5013.

\bibitem{kasaei2024vital}
H.~Kasaei and M.~Kasaei, ``{VITAL}: Visual teleoperation to enhance robot
  learning through human-in-the-loop corrections,'' \emph{arXiv preprint
  arXiv:2407.21244v1}, 2024.

\bibitem{chen2024arcap}
S.~Chen, C.~Wang, K.~Nguyen, L.~Fei-Fei, and C.~K. Liu, ``{ARCap: Collecting
  High-Quality Human Demonstrations for Robot Learning with Augmented Reality
  Feedback},'' in \emph{Proc. IEEE Int. Conf. Robot. Autom. (ICRA)}, 2025, pp.
  8291--8298.

\bibitem{fang2026robopocket}
J.~Fang, W.~Chen, H.~Xue, F.~Zhou, T.~Le, Y.~Wang, Y.~Zhang, J.~Lv, C.~Wen, and
  C.~Lu, ``{RoboPocket}: Improve robot policies instantly with your phone,''
  \emph{arXiv preprint arXiv:2603.05504}, 2026.

\bibitem{chi2023diffusion}
C.~Chi, S.~Feng, Y.~Du, Z.~Xu, E.~Cousineau, B.~C. Burchfiel, and S.~Song,
  ``{Diffusion Policy: Visuomotor Policy Learning via Action Diffusion},'' in
  \emph{Proc. Robot. Sci. Syst. (RSS)}, 2023.

\bibitem{ball2023rlpd}
P.~J. Ball, L.~Smith, I.~Kostrikov, and S.~Levine, ``Efficient online
  reinforcement learning with offline data,'' in \emph{Proceedings of the
  International Conference on Machine Learning}, 2023.

\bibitem{hogan1984organizing}
N.~Hogan, ``An organizing principle for a class of voluntary movements,''
  \emph{J. Neurosci.}, vol.~4, no.~11, pp. 2745--2754, 1984.

\bibitem{balasubramanian2012robust}
S.~Balasubramanian, A.~Melendez-Calderon, and E.~Burdet, ``A robust and
  sensitive metric for quantifying movement smoothness,'' \emph{IEEE Trans.
  Biomed. Eng.}, vol.~59, no.~8, pp. 2126--2136, 2012.

\bibitem{balasubramanian2015smoothness}
S.~Balasubramanian, A.~Melendez-Calderon, A.~Roby-Brami, and E.~Burdet, ``On
  the analysis of movement smoothness,'' \emph{J. Neuroeng. Rehabil.}, vol.~12,
  p. 112, 2015.

\end{thebibliography}

\clearpage
\appendices
\AddToHook{cmd/section/before}{\vspace{1pt}}
\AddToHook{cmd/subsection/before}{\vspace{1pt}}
\setlength{\dblfloatsep}{12pt plus 2pt minus 2pt}
\setlength{\abovecaptionskip}{3pt}
\setlength{\textfloatsep}{8pt plus 2pt minus 2pt}
\setlength{\dbltextfloatsep}{8pt plus 2pt minus 2pt}
\setlength{\floatsep}{8pt plus 2pt minus 2pt}
\AddToHook{env/equation/begin}{%
  \addtolength{\abovedisplayskip}{2pt}%
  \addtolength{\belowdisplayskip}{1pt}}
\section{Theory of Timely and Local Corrections}
\label{app:theory}
\subsection{Intervention Timing}
We use the finite-horizon process in Sec.~\ref{sec:preliminaries}, with the same initial distribution for all controllers. The analysis state contains the controller memory, including the active action chunk, so the physical-step process is Markov. The reference controller $\pi^\star$ has terminal value $V_T^\star=0$ and satisfies
\begin{equation}
Q_t^\star(x,a)=c_t(x,a)+\mathbb E[V_{t+1}^\star(x_{t+1})\mid x,a].
\label{eq:bellman_reference}
\end{equation}
This gives the same telescoping construction used in the DAgger performance analysis~\cite{ross2011dagger}.

\textit{Proof of Proposition~\ref{prop:timing}.}
Let $\mathcal F_t$ contain the rollout history and controller memory available before action $a_t$ executes, including the previewed chunk. The bounded stopping times $\tau,\tau'$ are defined with respect to $(\mathcal F_t)$. The learner supplies the prefix and the reference controller supplies the continuation. Hence
\begin{equation}
J(\pi^{[\tau]})=
\mathbb E_\pi\!\left[\sum_{t=0}^{\tau-1}c_t+V_\tau^\star(x_\tau)\right].
\label{eq:stopped_cost}
\end{equation}
Since $J(\pi^\star)=\mathbb E_{\rho_0}V_0^\star(x_0)$, subtracting and expanding the stopped value difference yields
\begin{equation}
\begin{aligned}
J(\pi^{[\tau]})-J(\pi^\star)
&=\mathbb E_\pi\sum_{t=0}^{T-1}\mathbf1[t<\tau]\\
&\quad\cdot\big[c_t+V_{t+1}^\star(x_{t+1})-V_t^\star(x_t)\big]\\
&=\mathbb E_\pi\sum_{t=0}^{\tau-1}A_t^\star(x_t,\pi).
\end{aligned}
\label{eq:stopped_telescope}
\end{equation}
The last equality uses Eq.~\ref{eq:bellman_reference} and the fact that $\mathbf1[t<\tau]$ is $\mathcal F_t$-measurable. Applying Eq.~\ref{eq:stopped_telescope} to $\tau'$ and subtracting proves Eq.~\ref{eq:timing}. A positive expected disadvantage over the waiting interval gives a positive cost difference.

An optimal reference controller has nonnegative disadvantages; a fixed human corrective controller can also satisfy the required sign condition on a particular failure interval. The identity itself needs neither optimality nor a sign assumption. It isolates the cost incurred before correction starts. In \sys{}, action preview helps the operator identify such an interval before executing the faulty part of the chunk.

\subsection{Correction Locality and Supervision Shift}
Represent a valid action chunk by normalized coordinates $z(C)\in\mathbb R^d$, using a fixed local orientation chart and consistent scaling of position, orientation, and gripper width. Padding is excluded. Let $q$ be the joint law of collection contexts and their actual pairs $(B,E)$. We compare the two targets under this same $q$. Let
\begin{equation}
\varepsilon^2=\mathbb E_q\|z(E)-z(B)\|^2<\infty.
\label{eq:paired_edit_size}
\end{equation}
In particular, selection of intervention contexts is held fixed in the comparison.

\textit{Proof of Eq.~\ref{eq:transport_bound}.}
By definition, the squared Wasserstein distance minimizes transport cost over all couplings of the two marginal distributions:
\begin{equation}
W_2^2(\mu_B,\mu_E)=
\inf_{\gamma\in\Gamma(\mu_B,\mu_E)}
\mathbb E_\gamma\|z_B-z_E\|^2.
\label{eq:wasserstein_definition}
\end{equation}
The recorded original--corrected pairs supply one admissible coupling. Evaluating its cost gives $W_2^2(\mu_B,\mu_E)\leq\varepsilon^2$, proving the claim.

\subsection{Effect on a Local Supervised Update}
For the same collection inputs $x$ and initialization $\theta_0$, define
\begin{equation}
\begin{aligned}
\mathcal L_C(\theta)&=\tfrac12\mathbb E_q\|f_\theta(x)-z(C)\|^2,\\
\theta_C^+&=\theta_0-\eta\nabla\mathcal L_C(\theta_0),
\qquad C\in\{B,E\}.
\end{aligned}
\label{eq:matched_updates}
\end{equation}
Assume differentiation and expectation can be interchanged and the parameter Jacobian $J_0(x)$ has operator norm at most $G$ on the collection inputs. On retained task contexts $x\sim q_{\mathrm{keep}}$, assume
\begin{equation}
\|f_{\theta_E^+}(x)-f_{\theta_B^+}(x)\|
\leq K\|\theta_E^+-\theta_B^+\|.
\label{eq:parameter_lipschitz}
\end{equation}
For example, a parameter Jacobian bounded by $K$ along the segment between these updates suffices.

\textit{Proof of Eq.~\ref{eq:update_bound}.}
The matched inputs and initialization cancel the original prediction term in the gradient difference:
\begin{equation}
\nabla\mathcal L_E(\theta_0)-\nabla\mathcal L_B(\theta_0)
=-\mathbb E_q[J_0(x)^\top\Delta].
\label{eq:gradient_difference}
\end{equation}
The triangle inequality and Cauchy--Schwarz then give
\begin{equation}
\begin{aligned}
\|\theta_E^+-\theta_B^+\|
&\leq\eta\mathbb E_q\|J_0(x)^\top\Delta\|\\
&\leq\eta G\mathbb E_q\|\Delta\|\leq\eta G\varepsilon.
\end{aligned}
\label{eq:parameter_update_bound}
\end{equation}
Squaring Eq.~\ref{eq:parameter_lipschitz} and averaging over retained contexts yields
\begin{equation}
\begin{aligned}
R_{\mathrm{keep}}
&:=\mathbb E_{q_{\mathrm{keep}}}
\|f_{\theta_E^+}(x)-f_{\theta_B^+}(x)\|^2\\
&\leq K^2\eta^2G^2\varepsilon^2.
\end{aligned}
\label{eq:retained_output_bound}
\end{equation}
If $\nabla\mathcal L_B(\theta_0)=0$, the original-target update leaves $\theta_0$ unchanged and the bound directly controls output drift from the original predictor.

Equations~\ref{eq:transport_bound} and~\ref{eq:update_bound} use the same paired correction size, but describe different effects: changing the supervision distribution and changing the learned predictor. Together they motivate correcting the failure with the smallest necessary departure from useful proposed motion. The comparison also accommodates stochastic proposals, since it does not require each recorded $B$ to equal a deterministic prediction. Spatial editing supplies these paired targets; FT and residual learning provide two ways to learn from them.
\clearpage
\section{AR Interface Design and Additional Visualizations}
\label{app:interface}
\begin{figure}[!b]
\centering
\includegraphics[width=\columnwidth]{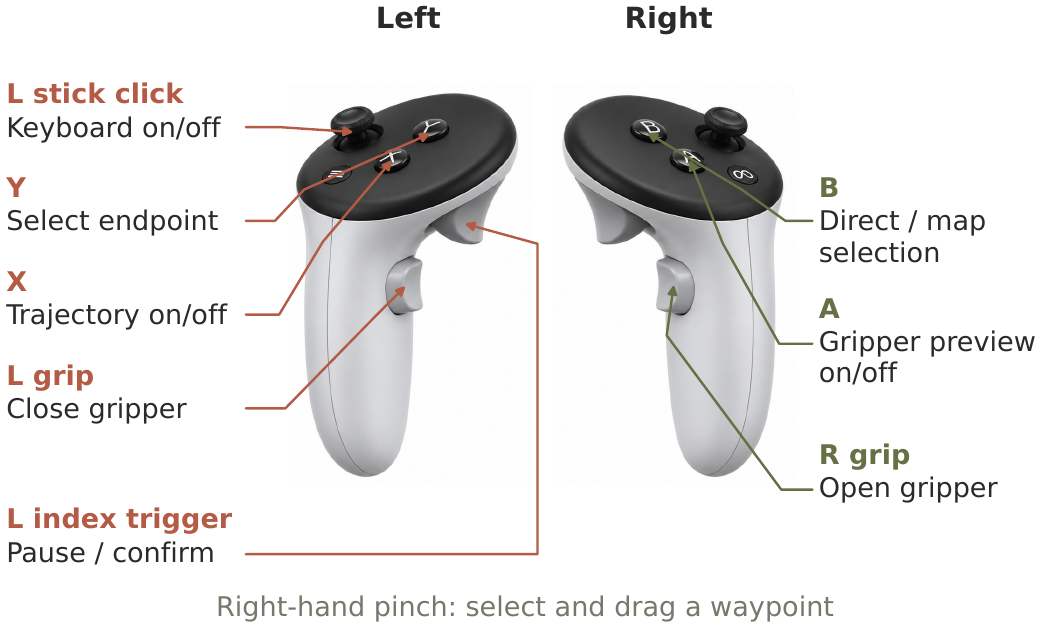}
\caption{Controller inputs for the single-arm interface. Face buttons control visualization and waypoint selection; the left thumbstick toggles the console. The left index trigger alternates between pausing for editing and confirming the correction. Side grips close or open the gripper targets. The controller views are illustrative, with the index triggers exposed.}
\label{fig:ar_controls}
\end{figure}

\begin{figure*}[!t]
\centering
\includegraphics[width=\textwidth]{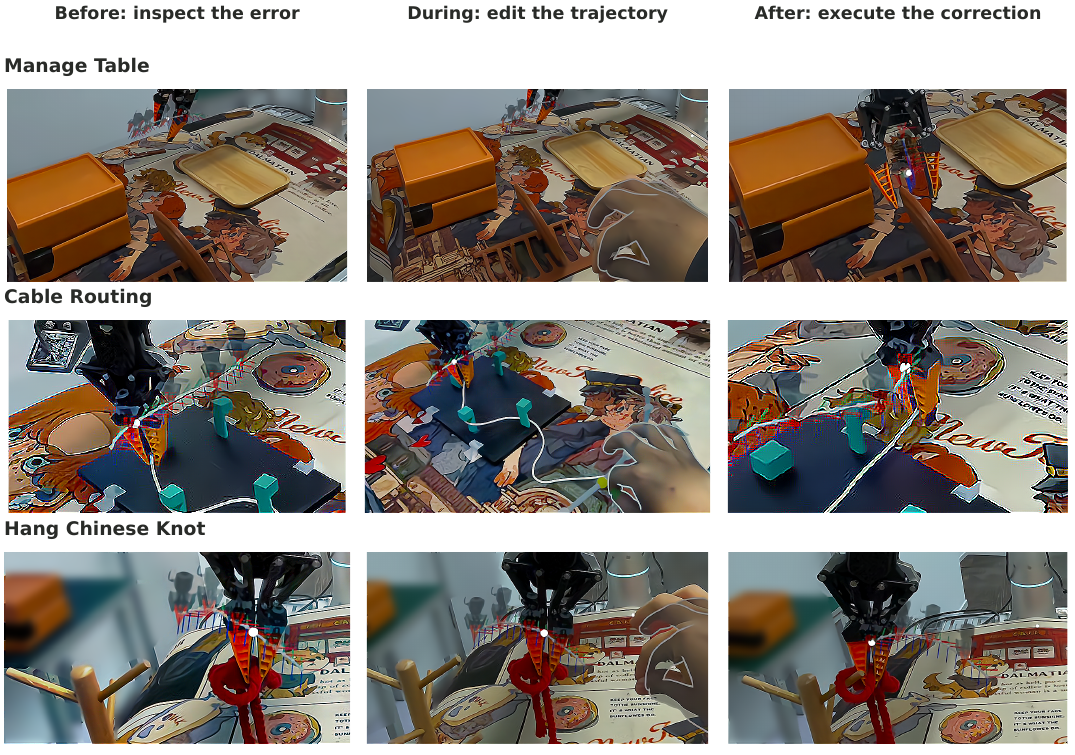}
\caption{AR intervention examples, organized by task (rows) and interaction stage (columns). Left: the original preview reveals an impending error. Middle: the operator edits a waypoint while execution is paused. Right: the robot follows the corrected trajectory toward task completion. Backgrounds are blurred to emphasize the robot, task objects, and trajectory overlays.}
\label{fig:ar_examples}
\end{figure*}

This appendix details the visual components and interaction controls of \sys{}. The interface combines a workspace-registered action preview, a virtual console, and spatial waypoint editing. Figures~\ref{fig:ar_calibration}--\ref{fig:ar_examples} show workspace calibration, rendering assets, display options, controller mapping, and intervention examples.

\subsection{Visualization and Virtual Console}
\begin{figure}[ht]
\centering
\includegraphics[width=\columnwidth]{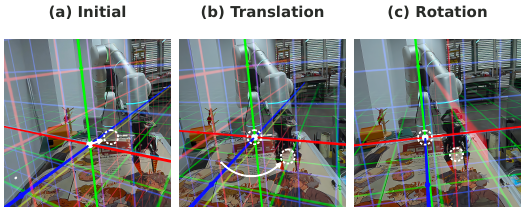}
\caption{Workspace calibration. (a) Initial misalignment. (b) Translation aligns the virtual origin with the robot base. (c) Rotation about the aligned origin brings the end-effector reference into alignment with the physical gripper. White dashed circles mark reference locations; arrows indicate the translation and rotation adjustments.}
\label{fig:ar_calibration}
\end{figure}

Before displaying policy predictions, the operator registers the robot frame to the AR workspace (Fig.~\ref{fig:ar_calibration}). Starting from an unaligned frame, the operator translates the virtual origin to the robot base, then rotates the frame about that origin until the virtual end-effector reference aligns with the physical gripper center. The calibrated transform is used for trajectory rendering and waypoint editing.

\begin{figure}[ht]
\centering
\includegraphics[width=\columnwidth]{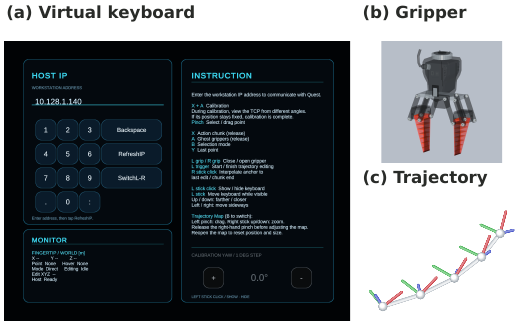}
\caption{AR visualization assets. (a) The virtual keyboard combines workstation address entry, interaction instructions, and a live status monitor. (b) The gripper model shows the end-effector pose and jaw opening. (c) Waypoints, connecting segments, and local coordinate axes visualize the planned trajectory.}
\label{fig:ar_assets}
\end{figure}

The headset receives the active action chunk from the workstation and renders its poses in the calibrated workspace frame. Points and connecting segments show the planned path, and local coordinate axes expose orientation changes (Fig.~\ref{fig:ar_assets}(c)). Virtual grippers placed along the path additionally show the planned end-effector orientation and jaw opening (Fig.~\ref{fig:ar_assets}(b)). Their poses and widths come from the corresponding actions in the chunk. During a drag, the selected waypoint is highlighted and its gripper pose updates with the correction.

\begin{figure}[t]
\centering
\includegraphics[width=\columnwidth]{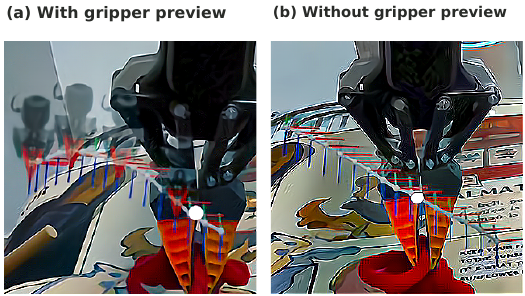}
\caption{Future trajectory visualization in AR. (a) Virtual grippers show the planned poses and openings along the path. (b) Disabling gripper rendering retains the waypoint path and pose axes. The two overlays can be toggled independently.}
\label{fig:ar_preview}
\end{figure}

The path and gripper overlays can be switched independently. Figure~\ref{fig:ar_preview} shows views with and without gripper rendering. The gripper preview makes the planned grasp configuration visible, while the path-only view reduces overlap when many future poses occupy a small region. Both views refer to the same action representation used for editing and execution.

The virtual console (Fig.~\ref{fig:ar_assets}(a)) provides numeric entry of the workstation address, an interaction guide, and a monitor for the fingertip position, hovered and selected waypoint indices, selection mode, and editing state. Pressing the left thumbstick shows or hides the console. It appears in front of the user when opened; moving the left thumbstick adjusts its position, which remains fixed in the workspace after placement.

\subsection{Selection and Execution Control}
Figure~\ref{fig:ar_controls} summarizes the controller mapping. Releasing X toggles the waypoint path and pose axes; releasing A toggles the virtual grippers. B switches between direct selection and the magnified trajectory map. Y enables automatic selection of the last waypoint, overriding the direct/map choice until toggled off. These controls let the operator inspect the plan and choose a waypoint before modifying it.

For direct selection, the operator brings the tracked right index fingertip to a waypoint and pinches to select and drag it. Endpoint selection removes the need to reach the last point. The magnified map brings intermediate waypoints within reach; a drag on this map is transformed back to the original trajectory. The map frame and scale remain fixed during the drag. Releasing the pinch finishes that drag, allowing further edits within the same intervention.

The left index trigger controls the intervention state machine. One press pauses robot execution and policy inference, retaining the active proposal and the execution anchor. While paused, the operator edits waypoint poses and inspects the updated preview. The left and right side grips set the gripper targets to closed and open, respectively, from the selected waypoint onward; if no waypoint is selected, the change starts at the paused anchor. Pose edits preserve the executed prefix. A second trigger press confirms the correction. The robot executes the edited suffix, then returns to normal policy inference.

\subsection{Intervention Examples}
Figure~\ref{fig:ar_examples} shows intervention examples across all three tasks, organized into three stages: inspecting a predicted error, editing the trajectory, and executing the corrected continuation. The displayed trajectory provides a common spatial reference throughout each intervention.

\clearpage
\section{Implementation and Training Details}
\label{app:parameters}
This appendix summarizes the interface configuration, trajectory editing parameters, and model training recipes.

\subsection{AR Interface}
The Quest~3 application is built in Unity~2022.3. Controller and hand states are transmitted at 60~Hz, and the workstation publishes trajectory previews at 60~Hz. Direct waypoint selection uses a 5~mm radius. Pinch selection begins above a strength of 0.85 and remains active until the strength falls to 0.50, providing hysteresis during dragging. Trajectory points have a 5~mm diameter, with 50~mm coordinate axes and 2.5~mm connecting lines. Gripper previews sample every fourth waypoint at opacity 0.75; the selected waypoint has an additional gripper preview. The magnified map starts at $3\times$ scale and fixes its reference frame and scale during each edit.

\subsection{Trajectory Editing and Execution}
The runtime represents each proposal with 16 waypoints on a 5~Hz action grid and interpolates commands at 100~Hz. The exponential editor in Eq.~\ref{eq:weights} uses decay parameter $\lambda=2$. Position offsets are added in Cartesian space, and weighted rotation-vector offsets are composed on $\mathrm{SO}(3)$. The anchor and executed prefix remain fixed, the selected waypoint receives the full offset, and subsequent waypoints retain a decaying influence. Gripper-width changes apply from the selected waypoint onward. During editing, execution and inference are paused; confirmation executes the corrected suffix before replanning. Conversion removes the pause interval and preserves the original--corrected pairs and execution anchors for supervision.

\newpage
\subsection{Policy Training and Post-Training}
The base policy uses two $224\times224$ RGB observations and proprioceptive histories separated by 0.2~s. Training windows use a source-frame stride of three. A DINOv2-L visual encoder conditions a diffusion U-Net with channel widths $[256,512,1024]$, kernel size 5, and a 128-dimensional diffusion-step embedding. Each action contains relative position, a 6D rotation representation, and gripper width. Training uses 50 diffusion steps; inference uses 16 DDIM steps to predict the 16-action chunk. Image augmentation combines a 0.95-ratio random crop with brightness, contrast, saturation, and hue jitter of 0.3, 0.4, 0.5, and 0.08, respectively.

FT initializes from the base checkpoint and updates the U-Net while keeping the visual encoder frozen. Offline demonstrations and online corrections are sampled from separate buffers. Online windows start at human-corrected frames, and a contiguous human-action mask restricts the denoising loss to corrected targets. Action normalization uses the offline demonstrations. Table~\ref{tab:optimization} summarizes the optimization recipes; the measured update counts and training durations for the cost comparison are reported in Table~\ref{tab:training_cost}.

\begin{table}[ht]
\caption{Optimization settings in the training recipes. Base denotes demonstration training. The base batch size is 32 for Hang Chinese Knot and 64 for the other tasks.}
\label{tab:optimization}
\centering
\small
\setlength{\tabcolsep}{3pt}
\begin{tabular}{lccc}
\toprule
Setting & Base & FT & Residual \\
\midrule
Learning rate & $3\!\times\!10^{-4}$ & $5\!\times\!10^{-5}$ & $3\!\times\!10^{-4}$ \\
Batch size & 32 / 64 & 64 & 32 \\
Warmup steps & 2000 & 500 & 100 \\
Optimizer & \multicolumn{3}{c}{AdamW, $\beta=(0.95,0.999)$} \\
Weight decay & \multicolumn{3}{c}{$10^{-6}$} \\
LR schedule & \multicolumn{3}{c}{Cosine} \\
\bottomrule
\end{tabular}
\end{table}

The residual model projects frozen observation features and the flattened base chunk to 256 dimensions each. Their concatenation passes through an MLP of widths $[512,512,256]$ with GELU, LayerNorm, and dropout 0.1. A zero-initialized head predicts a 7D geometric correction per waypoint: three position components, three rotation-vector components, and gripper width. The selected model has no gate and keeps the base policy and encoder frozen. Training uses masked Huber loss with threshold 1.0 and equal sampling mass for correction and zero-residual examples. The head learns the total correction relative to the frozen base; residual outputs are not recursively accumulated.

\end{document}